\documentclass[10pt,twocolumn,letterpaper]{article}
\usepackage[T1]{fontenc}

\usepackage[pagenumbers]{cvpr}      %

\usepackage{colortbl}

\definecolor{cvprblue}{rgb}{0.21,0.49,0.74}
\usepackage[pagebackref,breaklinks,colorlinks,allcolors=cvprblue]{hyperref}

\def\confName{CVPR}
\def\confYear{2027}

\title{Lower Cost, Better Actions: ManipISA for Open-Weight Robot Agents}

\author{
\begin{tabular}{c}
Lei Ye$^{1,*}$, Xin Li$^{2,*}$, Annan Wang$^{2}$, Zunhan Wang$^{2}$, Lei Yang$^{2}$, Ziying Song$^{2}$,\\
Jingyang Hu$^{3}$, Xiaotian Chen$^{1}$, Kehua Yang$^{1}$, Chau Yuen$^{2}$, Jie Xiong$^{2}$, Hongbo Jiang$^{1,\dagger}$\\[3pt]
$^{1}$Hunan University \quad $^{2}$Nanyang Technological University\\
$^{3}$University of Science and Technology of China\\[2pt]
{\small $^{*}$Equal contribution. $^{\dagger}$Corresponding author.}\\[6pt]
{\normalsize\normalfont \textbar\quad\href{https://github.com/Harbara-Ai/ManipISA}{\raisebox{-0.15em}{\includegraphics[height=1em]{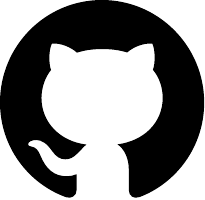}}\hspace{0.3em}\textcolor[rgb]{0,0,0.5}{Code}}\quad\textbar}
\end{tabular}
}

\begin{document}
\makeatletter
\g@addto@macro\@maketitle{\noindent\begin{minipage}{\textwidth}
    \centering
    \includegraphics[width=\textwidth]{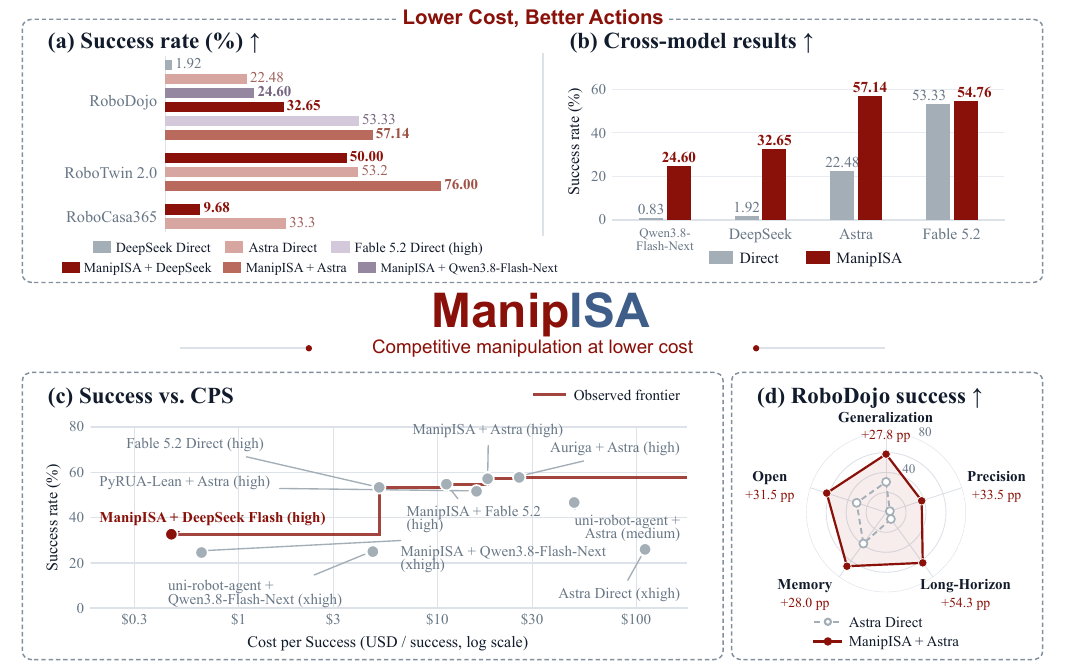}
    \captionof{figure}{\textbf{ManipISA at a glance.}
    (a) Success rates on RoboDojo, RoboTwin 2.0, and RoboCasa365. Astra references use RoboProbe~\cite{zhang2026astrarobodojo}, RoboDawn~\cite{guo2026robodawn}, and GAP Direct~\cite{galbot2026embodied}, respectively. 
    (b) RoboDojo results across LLMs.
    (c) RoboDojo success versus CPS, including the token costs of failed episodes.
    Each point uses the same cohort for its success rate and cost denominator.
    External references include PyRUA-Lean, uni-robot-agent, and Auriga~\cite{si2026pyrua,yuan2026unirobotagent,wang2026auriga}; costs are author-reported or estimated from token usage. 
    (d) Success across RoboDojo capability dimensions for ManipISA with Astra and the published RoboDojo Astra Direct reference.}
    \label{fig:manipisa-overview}
\end{minipage}\par
}
\makeatother
\maketitle
\begin{abstract}

Robot-use agents (RUAs) built on large language models (LLMs) now compete with vision-language-action (VLA) models and world action models (WAMs) on robot manipulation leaderboards. We ask how far agents can go when their advances depend entirely on frontier proprietary models, where it stops, and whether the token costs of repeated LLM calls are acceptable for practical deployment. Our system, ManipISA, provides agents with an interactive code-execution framework that enables competitive robotic manipulation with low-cost LLMs. Inspired by the layered abstraction of instruction set architectures (ISAs) in computer systems, ManipISA connects the LLM and the execution layer through explicit action semantics. The LLM handles high-level planning and target generation, while the execution layer computes robot motions, monitors execution, and verifies target attainment. Post-action visual and state feedback supports closed-loop replanning. 
Without privileged inputs, out-of-the-box ManipISA with DeepSeek Flash/high achieves a Score of 39.18 and a success rate of 32.65\% on RoboDojo, surpassing the published GPT-6 Astra direct-control baseline (28.97/22.48\%) and DeepSeek Flash baseline (2.99/1.92\%), as well as several vision-language-action (VLA) and world action model (WAM) baselines. Under the evaluated configuration, it achieves a token API cost per success (CPS) of \$0.4592. We also evaluate ManipISA with GPT-6 Astra as its planner, achieving a success rate of 57.14\% and a Score of 61.31 across the full RoboDojo task suite.

\end{abstract}    
\section{Introduction}
\label{sec:intro}

RUAs built on frontier foundation models (e.g., GPT-6 Astra~\cite{OpenAI_GPT6Astra}, Claude Fable 5.2~\cite{Anthropic_Fable52}) have recently demonstrated competitive zero-shot performance on robotic manipulation benchmarks, highlighting their potential for embodied AI.
These agents generate control programs from task instructions and visual observations~\cite{liang2022codeaspolicies,singh2023progprompt} and adjust their actions based on execution feedback~\cite{huang2022innermonologue}.
Whereas VLA models~\cite{physicalintelligence2025pi05} and WAMs~\cite{wang2026openwam,guo2026xwam} encode manipulation capabilities through training, agent harnesses can draw on LLMs' existing reasoning and programming capabilities without requiring policy retraining for every adaptation.
Explicit control logic also makes failures easier to diagnose and individual components easier to revise, enabling more flexible and inspectable system iteration~\cite{fu2026capx,lu2026aspire}.

Existing agent harnesses have improved the capabilities and efficiency of robot-use agents through primitive composition, selective observation, unified tool interfaces, and execution monitoring~\cite{si2026pyrua,gao2026hexashell,yuan2026unirobotagent,wang2026auriga}.
However, repeated model calls and redundant observations incur substantial token costs~\cite{si2026pyrua,Anthropic_CodeExecutionMCP} that cannot be fully addressed by optimizations such as efficient caching alone.
The resulting inference costs pose a major barrier to practical deployment: on a subset of RoboDojo, GPT-6 Astra with GAP Direct~\cite{galbot2026embodied} has an average of approximately 22.65 million tokens per episode, corresponding to an estimated token API cost of \$28.82 per episode at standard base rates~\cite{galbot2026embodied}.
Therefore, reducing the inference cost of task completion is urgently needed to enable the practical deployment and large-scale application of RUA.

Switching to a low-cost planning model offers a direct way to reduce inference costs. However, if execution failures and repeated attempts increase, the price advantage of individual model calls may not translate into lower costs at the task level. To capture this relationship, we use Cost per Success (CPS), defined as the total token API cost across all evaluation episodes, including failed episodes, divided by the number of successful episodes. We ask:
\textit{How can we divide responsibilities between the planner and the executor to lower the agent's CPS while preserving its performance?}

To address this question, we introduce ManipISA, which defines an ISA-inspired contract between the planner and the execution runtime~\cite{waterman2014riscv}.
This contract couples explicit geometric action targets with target-preserving execution, measured arrival checks, and feedback after each physical action.
The planner specifies the intended position and orientation; the runtime preserves that target during motion solving, monitors tracking, and reports measured arrival or execution failure.
Each code cell permits at most one state-changing robot primitive, followed by fresh visual and numerical feedback for the next planning decision. This division of labor addresses cost efficiency from two directions: delegating geometric computation and execution verification to the runtime makes lower-cost planners viable, while reachability checks and execution feedback help identify and correct ineffective actions before further attempts accumulate.

We evaluate ManipISA in terms of both task performance and CPS on three simulation benchmarks: RoboDojo, RoboCasa365, and RoboTwin 2.0. Figure~\ref{fig:manipisa-overview} summarizes the results across benchmarks, planning models, and cost-efficiency measures. On RoboDojo, ManipISA with DeepSeek Flash/high achieves a CPS of just \$0.4592; for reference, GPT-6 Astra with GAP Direct has an estimated token API CPS of approximately \$110.83 on a ten-task RoboDojo subset~\cite{galbot2026embodied}. ManipISA with DeepSeek Flash/high achieves a task progress score of 39.18 and a success rate of 32.65\%, surpassing the published GPT-6 Astra--RoboProbe reference (28.97 / 22.48\%)~\cite{zhang2026astrarobodojo} and demonstrating the advantages of combining ManipISA with low-cost models in terms of manipulation performance and inference cost. On RoboCasa365 and RoboTwin 2.0, ManipISA with DeepSeek Flash/high achieves CPS values of \$0.6042 and \$0.3431, respectively. These results further support the applicability of ManipISA to low-cost task execution across different simulation benchmarks.

Our contributions are threefold:
\begin{itemize}
    \item We introduce ManipISA, an \textbf{ISA-style planner--runtime contract} that separates high-level planning from motion execution through geometric action instructions with explicit position and orientation semantics.

    \item We develop a \textbf{target-preserving execution runtime} that solves motions, monitors tracking deviations, and checks arrival against measured state \textbf{without additional model calls}, returning fresh visual and numerical feedback after each physical action.

    \item We achieve \textbf{competitive manipulation at low CPS} with low-cost planners: DeepSeek Flash reaches 32.65\% success at \$0.4592 CPS on RoboDojo, with CPS remaining below \$0.67 across RoboDojo, RoboTwin 2.0, and RoboCasa365.
\end{itemize}

\section{Related Work}
\label{sec:related_work}

\paragraph{LLM-based robot-use agents.}
RoboProbe demonstrates zero-shot robot control with GPT-6 Astra~\cite{zhang2026astrarobodojo}. CaP-X studies primitive abstraction, interaction, and perceptual grounding~\cite{fu2026capx}, while ASPIRE refines programs and accumulates reusable skills~\cite{lu2026aspire}. Code execution with MCP processes intermediate tool results outside the model context~\cite{Anthropic_CodeExecutionMCP}; PyRUA-Lean reduces calls and tokens through primitive composition and selective observation~\cite{si2026pyrua}. HexaShell shares tools across simulation and physical robots~\cite{gao2026hexashell}, and uni-robot-agent unifies interfaces and feedback for open-weight models~\cite{yuan2026unirobotagent}. Auriga combines geometric measurements, trajectory previews, and execution monitoring for recovery~\cite{wang2026auriga}. ManipISA defines a planner--runtime contract that binds target specification, execution, and measured arrival checks to the same requested pose. It couples tracking monitoring with a fixed post-action feedback boundary: each physical action returns fresh visual and numerical feedback before the next planning decision.

\paragraph{Vision-language-action models.}
VLA models learn to map visual observations and language instructions to robot actions. $\pi_{0.5}$ combines robot experience, semantic supervision, and web data to improve generalization to unfamiliar environments~\cite{physicalintelligence2025pi05}, while Xiaomi-Robotics-1 scales pretraining with large collections of real-world trajectories and subsequently aligns the policy with robot embodiments and language instructions~\cite{xiaomiroboticsteam2026xr1}. Beyond scaling data, G0.5 integrates reasoning and action tokens within a single autoregressive stream, using a cross-embodiment action tokenizer and visual memory~\cite{liu2026g05}. These approaches show that learned policies can incorporate both semantic reasoning and motor capabilities. 

\paragraph{World-action models.}
WAMs couple predictive environment modeling with action learning to exploit representations of physical dynamics for robot control, include OpenWAM-$\alpha$, X-WAM, and Fast-WAM. OpenWAM systematically studies world-action pretraining, emphasizing dedicated action capacity, world-to-action information flow, and synchronized joint denoising~\cite{wang2026openwam}. X-WAM combines future multi-view RGB-D prediction with action generation and uses asynchronous denoising to balance action inference efficiency and world-generation quality~\cite{guo2026xwam}. Fast-WAM retains video co-training but omits explicit future prediction at inference time, showing that future video generation is not required by every WAM deployment~\cite{yuan2026fastwam}. These methods investigate learned dynamics representations and policy inference efficiency. 

\section{ManipISA}
\label{sec:method}

\begin{figure*}[t]
    \centering
    \includegraphics[width=\textwidth]{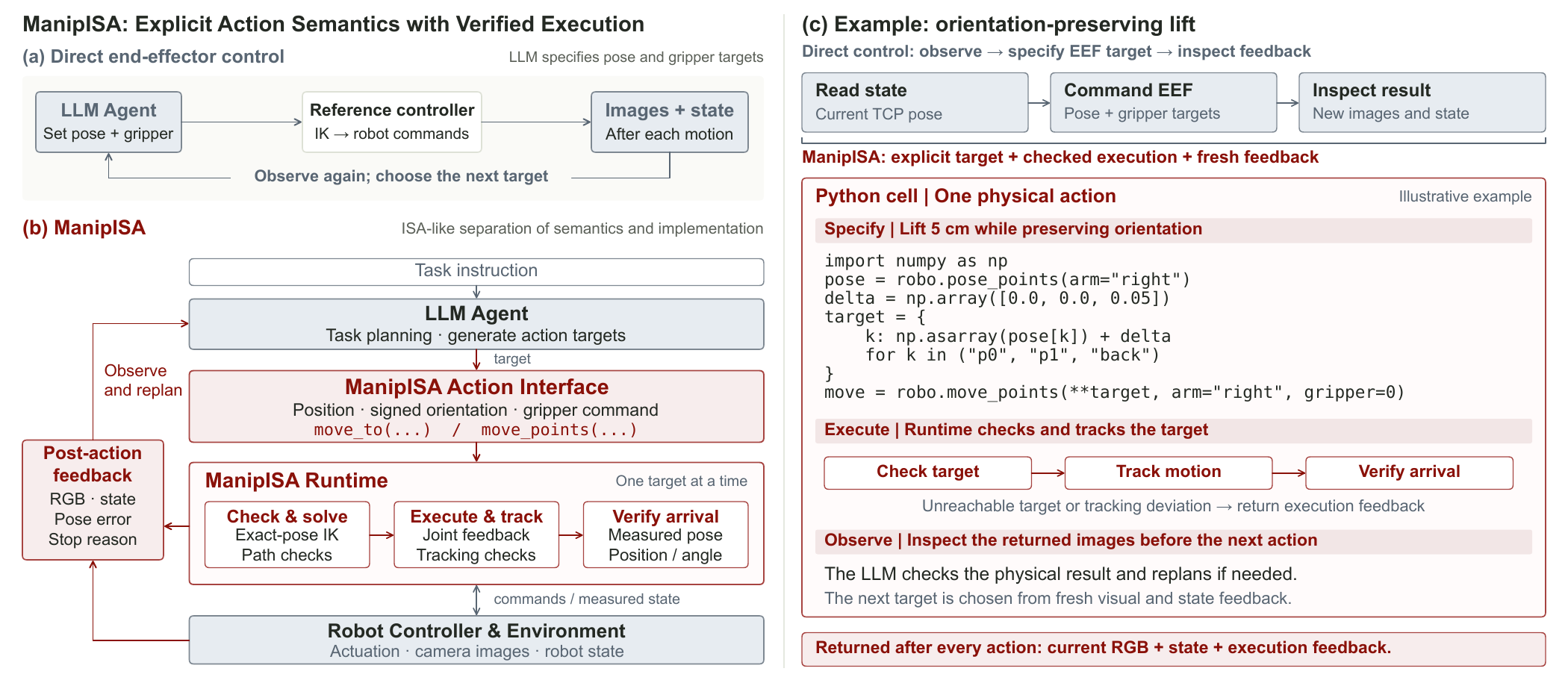}
    \caption{\textbf{ManipISA combines explicit action semantics with verified execution.}
    (a) Direct end-effector control converts LLM-generated pose and gripper targets into robot commands through inverse kinematics.
    (b) ManipISA preserves the requested action target across target construction, motion computation, and arrival verification, returning the measured outcome to the planner.
    (c) Translating all three ordered reference points upward by 5\,cm constructs an orientation-preserving lift.
    The runtime executes and verifies the target, then returns fresh visual and state feedback.}
    \label{fig:manipisa}
\end{figure*}

\subsection{System Overview}
\label{sec:method:overview}

ManipISA provides a unified instruction execution interface that defines an action's geometric meaning, execution constraints, and returned outcome together.
We adopt the layered abstraction of computer instruction set architectures (ISAs), allowing an LLM to control the robot through explicit action targets whose realization and verification are handled by the runtime.
As shown in Fig.~\ref{fig:manipisa}, the design connects three components: pose instructions with explicit axis directions, execution that preserves the requested target, and feedback after each action.
This interface links spatial target interpretation, motion execution, and outcome assessment, enabling the planner to revise subsequent actions using measured execution errors.

The LLM accesses the interface through a persistent interactive Python session that retains variables and helper functions across calls~\cite{si2026pyrua}.
It combines visual observations, perception tools, and geometric computations to construct targets, while the runtime handles joint-level solving, tracking, and convergence checks.
These numerical procedures require no additional LLM calls, allowing the model to focus its reasoning on task decisions and target revision.
Target construction uses RGB images, camera calibration, and proprioception on RoboDojo and RoboCasa365, and additionally uses interface-provided depth observations on RoboTwin 2.0.
SAM~3~\cite{carion2025sam3} accepts text or image-point prompts and supplies two-dimensional regions for geometric localization.
In RGB-only settings, calibrated geometry tools estimate spatial locations from segmented regions and consistency across views; pixel-to-plane projection instead uses an explicitly specified height.
The planner constructs action targets from these estimates without reading hidden object poses.

\subsection{Action Instructions with Explicit Geometry}
\label{sec:method:interface}

A motion instruction consists of an arm identifier, a target pose $T^{\star}=(R^{\star},\mathbf{p}^{\star})$ in the world frame, a gripper command, and a path mode.
The gripper command specifies opening, closing, or holding, while the path mode selects Cartesian interpolation, joint interpolation, or automatic selection.
We expose a direct-pose interface, \texttt{move\_to}, and an ordered three-point interface, \texttt{move\_points}, both of which resolve to the same target pose and enter the same execution procedure.
In the RoboDojo backend, \texttt{move\_to} takes pitch, yaw, and roll in degrees, with rotations acting on column vectors as
\begin{equation}
R^{\star}=R_z(90^{\circ}+\mathrm{yaw})\,R_y(\mathrm{pitch})\,R_x(\mathrm{roll}).
\label{eq:pose-angle-convention}
\end{equation}
Each omitted angle takes its corresponding value from the current measured pose decomposed under this convention.
Within $1^{\circ}$ of a vertical tool axis, the decomposition sets roll to zero and encodes the tool-axis twist in yaw.

The ordered three-point interface expresses tool position and orientation using two jaw reference points and a rear reference point~\cite{QooTech_Q0Preview}.
Let $\mathbf{p}_0$ and $\mathbf{p}_1$ be the ordered jaw references and $\mathbf{b}$ the rear point; the tool center point (TCP) and its axes are defined by
\begin{equation}
\begin{aligned}
\mathbf{c} &= (\mathbf{p}_0+\mathbf{p}_1)/2, \qquad
\mathbf{v}=\mathbf{p}_1-\mathbf{p}_0,\\
\mathbf{x} &= \frac{\mathbf{c}-\mathbf{b}}{\lVert\mathbf{c}-\mathbf{b}\rVert_2},\\
\mathbf{y} &= \frac{\mathbf{v}-\mathbf{x}(\mathbf{x}^{\top}\mathbf{v})}
{\lVert\mathbf{v}-\mathbf{x}(\mathbf{x}^{\top}\mathbf{v})\rVert_2},
\qquad \mathbf{z}=\mathbf{x}\times\mathbf{y},\\
T^{\star} &= \bigl([\mathbf{x}\;\mathbf{y}\;\mathbf{z}],\mathbf{c}\bigr).
\end{aligned}
\label{eq:ordered-pose}
\end{equation}
The tool axis $\mathbf{x}$ and signed jaw axis $\mathbf{y}$ jointly determine orientation, so exchanging $\mathbf{p}_0$ and $\mathbf{p}_1$ rotates the target by $180^{\circ}$ about the tool axis.
The separation between jaw reference points participates only in pose definition; gripper opening is controlled by the separate command.
Before execution, the RoboDojo backend requires a rear-reference axis of at least 5\,mm, a jaw-reference separation of 5--85\,mm, and an orthogonalized jaw vector of at least 1\,mm.
Non-finite or degenerate inputs are rejected, avoiding error amplification during normalization or an arbitrary replacement of the requested orientation.

This representation lets the planner compose action targets directly through geometric operations.
Applying the same rigid transformation to all three points applies that transformation to the decoded TCP pose.
For example, the lift in Fig.~\ref{fig:manipisa}(c) adds $(0,0,0.05)^{\top}$ meters to all three points, moving the position upward by 5\,cm while preserving orientation.
Translation, rotation, and orientation preservation can thus be expressed through consistent spatial operations without requiring the model to derive individual joint commands.

\begin{figure*}[t]
    \centering
    \includegraphics[width=\textwidth]{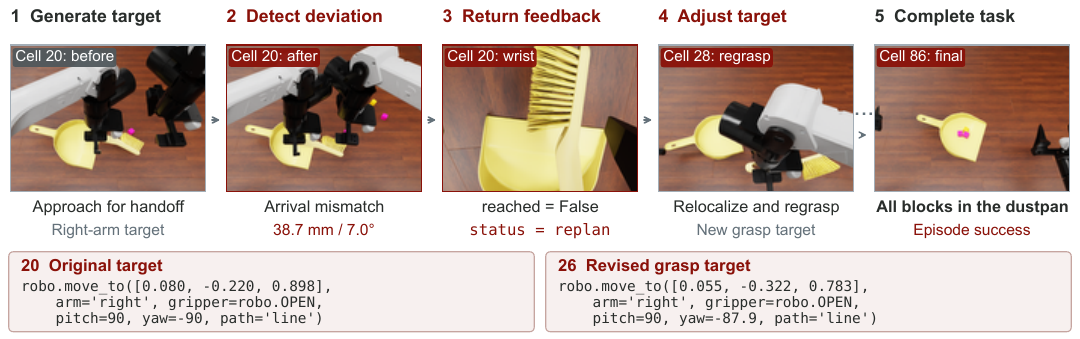}
    \caption{\textbf{ManipISA recovers from an execution mismatch in a RoboDojo sweeping task:} after a handoff motion, the runtime detects a 38.7\,mm position error and a $7.0^{\circ}$ orientation error and returns fresh visual and state feedback.
    The DeepSeek agent relocalizes the broom, revises its grasp target, and subsequently collects all three blocks in the dustpan.}
    \label{fig:execution-recovery}
\end{figure*}

\subsection{Target Preservation and Measured Execution}
\label{sec:method:runtime}

\paragraph{Preserving the requested target.}
The RoboDojo runtime uses joint-limited damped least-squares inverse kinematics (IK), initialized primarily from measured joints, with multiple initializations searching for the same target $T^{\star}$.
A candidate solution must meet solver tolerances of 2\,mm and $1^{\circ}$ and pass the table-clearance check before being used for path generation.
It can vary IK initializations or change the path type in automatic mode, but cannot satisfy a request by flipping the gripper orientation or substituting a nearby pose.
This constraint gives the planner's requested position and orientation the same meaning during motion computation and final verification.

Cartesian mode solves IK along interpolated poses, while joint mode interpolates toward a joint solution for the target pose.
Automatic mode first attempts a Cartesian path and then a joint path if necessary; an explicitly requested Cartesian path is never automatically replaced.
Before execution, the runtime checks for an acceptable IK solution, table clearance along the path, and compliance with the motion-step limit.
In the RoboDojo configuration, requests exceeding 75 motion steps are rejected before actuation and prompt the planner to choose an intermediate pose.
Failure to find an acceptable solution or path returns a replanning status, indicating failure of the current search and checks rather than a proof of geometric unreachability.
This feedback lets the planner revise the target or add an intermediate pose while preserving the geometric meaning of the original request.

\paragraph{Responding to tracking deviations.}
For an accepted path, the runtime issues one joint command at a time, then reads joint state and compares measured and commanded positions after the corresponding environment action step.
These steps count environment action calls, rather than model calls or internal physics integration steps.
The tracking error at step $k$ is the largest absolute joint discrepancy,
\begin{equation}
e_q(k)=\lVert\mathbf{q}^{\mathrm{meas}}_k-\mathbf{q}^{\mathrm{cmd}}_k\rVert_{\infty}.
\label{eq:tracking-error}
\end{equation}
A discrepancy above 0.5\,rad in one step, or above 0.2\,rad for three consecutive steps, stops further waypoint execution and returns a replanning status.
This intervention lets the planner revise its target after execution diverges, avoiding continued progression through a motion sequence that the robot is no longer following.

\paragraph{Verifying arrival from measured state.}
After completing the waypoints, the runtime holds the final command for up to 12 settling steps and obtains the TCP pose through forward kinematics of measured joint positions.
For the measured pose $(\hat{R},\hat{\mathbf{p}})$ and requested pose $(R^{\star},\mathbf{p}^{\star})$, position and orientation errors are
\begin{equation}
\begin{aligned}
e_p &= \lVert\hat{\mathbf{p}}-\mathbf{p}^{\star}\rVert_2,\\
e_R &= \arccos\!\left(\operatorname{clip}\!\left(
\frac{\operatorname{tr}({R^{\star}}^{\top}\hat{R})-1}{2},-1,1
\right)\right).
\end{aligned}
\label{eq:arrival-error}
\end{equation}
The geometric arrival flag is true only when $e_p\leq5$\,mm and $e_R\leq5^{\circ}$.
The return value also retains execution status, final pose, residual errors, remaining translation, and the stopping reason, allowing the planner to distinguish interrupted motion from target attainment.
The arrival flag describes the end-effector pose, while the planner assesses the object interaction using post-action images.

\subsection{Replanning after Each Physical Action}
\label{sec:method:feedback}

ManipISA enforces at most one state-changing robot primitive per code cell at the code-execution boundary.
A second action call within the same cell is rejected before execution, so a subsequent physical action requires a new model decision.
After each action, the system automatically returns fresh images and robot state together with the measured execution result.
This design makes post-action observation part of the decision loop, reducing the burden on the model to schedule image requests and decide when feedback is needed.

Numerical feedback describes where the robot actually arrived and the remaining discrepancy, while visual feedback reveals what happened to the target object.
The planner uses this evidence to continue, relocalize, revise a grasp pose, or insert an intermediate target.
In the sweeping example in Fig.~\ref{fig:execution-recovery}, feedback after a handoff mismatch allows the DeepSeek agent to relocalize the broom, revise its grasp target, and subsequently complete the task.

Variables and geometry helpers persist between actions, while IK solving, tracking monitoring, and settling remain inside the runtime.
Different planning models can therefore use the robot through the same action semantics and execution feedback, giving low-cost models access to the full motion execution machinery.
See the supplementary material for solver initializations, joint limits, path discretization, control timing, perception configurations, and benchmark-specific backend adaptations.

\section{Experiments}
\label{sec:experiments}

\begin{table*}[t]
\centering
\caption{\textbf{Results on RoboDojo.}
Capability entries report SR (\%) / Score (0--100); Avg. reports weighted averages for our results; published baselines retain the aggregation used in their respective sources.
VLA/WAM results, uni-robot-agent results, and Qwen3.8-Flash-Next results with RoboProbe, RPent, and GAP (Hybrid) are taken from Table~1 of~\cite{yuan2026unirobotagent}.
Local results are marked $^{*}$.}
\label{tab:robodojo-model-harness}
\begingroup
\setlength{\tabcolsep}{3pt}
\renewcommand{\arraystretch}{1.13}
\footnotesize
\resizebox{\textwidth}{!}{%
\begin{tabular}{llccccccc}
\toprule
\textbf{Model} & \textbf{Harness} & Gen. & Prec. & Long-Hor. & Memory & Open & \textbf{Avg.} & \shortstack{\textbf{Token CPS}\\(\$)} \\
\midrule
\multicolumn{9}{c}{VLA \& WAM~\cite{yuan2026unirobotagent}} \\
\midrule
$\pi_{0.5}$ & - & 8.17/13.38 & 5.50/12.40 & 14.67/23.54 & 4.67/5.89 & 1.67/1.98 & 6.93/11.44 & - \\
Hy-Embodied-0.5-VLA & - & 8.39/11.78 & 8.00/13.81 & 14.92/25.74 & 12.11/13.37 & 0.58/0.65 & 8.80/13.07 & - \\
OpenWAM-$\alpha$ & - & 14.83/20.71 & 9.25/18.45 & 25.33/34.93 & 9.11/10.41 & 1.08/1.41 & 11.92/17.18 & - \\
Xiaomi-Robotics-1 & - & 17.00/23.54 & 18.83/26.69 & 23.67/38.39 & 6.56/7.81 & 3.58/3.94 & 13.93/20.07 & - \\
\midrule
\multicolumn{9}{c}{Agent}
\\
\midrule
GPT-6 Astra & RoboProbe~\cite{zhang2026astrarobodojo} & 30.50/33.36 & 4.00/12.65 & 8.25/21.45 & 38.67/43.04 & 31.00/34.36 & 22.48/28.97 & - \\
GPT-6 Astra & uni-robot-agent~\cite{yuan2026unirobotagent} & 31.94/37.15 & 20.83/28.75 & 39.58/50.31 & 80.56/80.56 & 60.42/62.71 & 46.67/51.90 & $\approx$48.77 \\
GPT-6 Astra & HexaShell-Preview~\cite{robodojoLeaderboard} & 34.50/39.22 & 32.00/41.25 & 31.50/42.91 & 81.00/84.53 & 55.25/57.97 & 46.85/53.18 & - \\
GPT-6 Astra & PyRUA-Lean~\cite{si2026pyrua} & 45.83/50.65 & 37.25/47.02 & 48.00/63.26 & 63.00/63.00 & 64.00/67.09 & 51.62/58.20 & \textbf{15.74} \\
GPT-6 Astra & Auriga~\cite{wang2026auriga} & 48.89/52.90 & 38.50/46.30 & 45.24/62.10 & 92.99/93.40 & 63.08/65.40 & \textbf{57.74}/\textbf{64.00} & $\approx$25.79 \\
\rowcolor[HTML]{FBF1F0}
GPT-6 Astra & \textbf{ManipISA}$^{*}$ & 58.33/66.67 & 37.50/41.88 & 62.50/67.50 & 66.67/66.67 & 62.50/62.50 & 57.14/61.31 & 17.8981 \\
\addlinespace[2pt]
DeepSeek Flash & RoboProbe~\cite{zhang2026astrarobodojo} & 1.67/2.42 & 0.00/1.75 & 0.00/2.12 & 1.67/2.17 & 6.25/6.50 & 1.92/2.99 & - \\
DeepSeek-V4.1-Flash & uni-robot-agent~\cite{yuan2026unirobotagent} & 16.67/20.35 & 6.25/16.25 & 4.17/14.79 & 36.11/38.33 & 43.75/45.83 & 21.39/27.11 & $\approx$4.64 \\
\rowcolor[HTML]{FBF1F0}
DeepSeek Flash & \textbf{ManipISA}$^{*}$ & 25.00/27.50 & 18.75/30.62 & 14.58/29.69 & 38.89/38.89 & 58.33/61.67 & \textbf{32.65}/39.18 & \textbf{0.4592} \\
\addlinespace[2pt]
Qwen3.8-Flash-Next & RoboProbe~\cite{yuan2026unirobotagent} & 0.00/0.35 & 0.00/0.83 & 0.00/3.75 & 0.00/0.00 & 4.17/4.58 & 0.83/1.90 & - \\
Qwen3.8-Flash-Next & RPent~\cite{yuan2026unirobotagent} & 5.56/9.24 & 4.17/8.02 & 4.17/12.40 & 5.56/5.56 & 2.08/3.54 & 4.31/7.75 & - \\
Qwen3.8-Flash-Next & GAP (Hybrid)$^{\dagger}$~\cite{yuan2026unirobotagent} & 13.89/19.31 & 8.33/16.46 & 18.75/28.85 & 16.67/16.67 & 22.92/23.75 & 16.11/21.01 & - \\
Qwen3.8-Flash-Next & uni-robot-agent~\cite{yuan2026unirobotagent} & 18.06/21.60 & 2.08/10.21 & 6.25/23.75 & 52.78/54.72 & 45.83/46.67 & \textbf{25.00}/31.39 & $\approx$4.74 \\
\addlinespace[2pt]
\rowcolor[HTML]{FBF1F0}
Qwen3.8-Flash-Next & \textbf{ManipISA}$^{*}$ & 16.67/18.06 & 16.67/24.82 & 20.83/33.70 & 50.00/52.78 & 29.17/31.25 & 24.60/29.80 & \textbf{0.6509} \\
\addlinespace[2pt]
Claude Fable 5.2 & Direct$^{*}$ & 66.67/66.67 & 33.33/39.17 & 0.00/0.00 & 100.00/100.00 & 75.00/75.00 & 53.33/55.67 & \textbf{5.0978} \\
\rowcolor[HTML]{FBF1F0}
Claude Fable 5.2 & \textbf{ManipISA}$^{*}$ & 50.00/60.83 & 75.00/76.88 & 37.50/55.62 & 50.00/50.00 & 62.50/62.50 & \textbf{54.76}/61.67 & 11.0996 \\
\bottomrule
\end{tabular}%
}
\endgroup
\vspace{2pt}
\begin{minipage}{\textwidth}
\scriptsize
Astra, Qwen3.8-Flash-Next and Fable ManipISA cover $42 \times 3$ tasks each.
DeepSeek uses 10 seeds across 42 tasks. 
$^{\dagger}$ GAP (Hybrid) incorporates $\pi_{0.5}$.
HexaShell-Preview uses the supplied leaderboard snapshot.
$\approx$: reconstructed public estimates; uni-robot-agent omits unrecoverable usage, while Auriga uses base rates without unreported surcharges.
Rates follow each token source; simulator, GPU and development costs are excluded.
Dashes indicate unavailable same-cohort costs or inapplicability to token API billing.
\end{minipage}
\end{table*}

Our experiments ask whether structured instruction execution can enable competitive robot manipulation with low-cost LLMs while keeping CPS low.
We evaluate task performance together with CPS and then use runtime ablations to examine how execution reliability contributes to cost efficiency.

\subsection{Experimental Setup}
\label{sec:experimental-setup}

\paragraph{Benchmarks and models.}
We evaluate on RoboDojo~\cite{chen2026robodojo}, RoboTwin 2.0~\cite{chen2025robotwin2}, and RoboCasa365~\cite{nasiriany2026robocasa365}.
RoboDojo's 42 tasks cover Generalization, Precision, Long-Horizon, Memory, and Open instruction following.
Our RoboDojo agent uses RGB images, camera calibration, and robot state, without simulator depth, hidden object poses, or task-verifier feedback.
DeepSeek Flash, GPT-6 Astra, and Claude Fable 5.2 use high reasoning effort; Qwen3.8-Flash-Next uses xhigh.

\paragraph{Evaluation protocol.}
The main DeepSeek evaluation covers 42 tasks across 10 random seeds, yielding 420 scheduled evaluations. Eighteen evaluations had missing usage records due to communication interruptions and were rerun, bringing the total number of execution attempts to 438.
Both the overall and per-dimension success rates include the original attempts and the reruns, with the overall rate computed over all 438 execution attempts.
The ManipISA configurations for Astra, Qwen3.8-Flash-Next, and Fable are each evaluated on the full RoboDojo task suite across 3 random seeds.
As an additional evaluation beyond our main DeepSeek experiments, we evaluate ManipISA with GPT-6 Astra on 50 tasks in the RoboTwin 2.0 Clean setting, with three trial per task, obtaining 114 successes (76.00\%).
We use published Direct, agent-harness, and VLA/WAM results as references, and examine runtime mechanisms through fixed-configuration ablations.
The table notes specify the evaluation protocols, sources, and cost conventions of these references.

\paragraph{Metrics.}
We report episode success rate, RoboDojo's progress Score on a 0--100 scale, and CPS; results for the five capability dimensions are additionally given in Table~\ref{tab:robodojo-model-harness}.
For $N$ episodes with cost $c_i$ and binary success $s_i$, we divide total token API expenditure by the number of successful episodes:
\begin{equation}
    \mathrm{CPS}=\frac{\sum_{i=1}^{N} c_i}{\sum_{i=1}^{N} s_i}.
    \label{eq:cps}
\end{equation}
This accounts for inference spent on both successful and failed episodes, measuring the cost of obtaining a success.
Costs use recorded usage and the corresponding API rates, including applicable caching discounts; estimates with missing usage are marked as lower bounds.

\subsection{Competitive Manipulation with a Low-Cost Model}
\label{sec:robodojo-results}

\paragraph{ManipISA with DeepSeek exceeds the frontier Direct reference.}
Without privileged inputs, ManipISA with DeepSeek Flash achieves 32.65\% success and a Score of 39.18 in our main evaluation.
In Table~\ref{tab:robodojo-model-harness}, its overall success rate and Score both exceed the published Astra--RoboProbe reference and all listed VLA/WAM policies.
This result supports ManipISA's central motivation: an explicit, verifiable action interface can make a low-cost planner's existing capabilities useful for competitive robot manipulation.

\paragraph{ManipISA achieves low CPS.}
ManipISA with DeepSeek achieves a CPS of \$0.4592, the lowest available value in Table~\ref{tab:robodojo-model-harness}.
Compared with the published DeepSeek-V4.1-Flash--uni-robot-agent results~\cite{yuan2026unirobotagent}, ManipISA with DeepSeek Flash achieves a higher success rate (32.65\% versus 21.39\%) at approximately one-tenth the CPS (\$0.4592 versus approximately \$4.64).
This comparison highlights the favorable balance between task performance and cost per success achieved by ManipISA.

\subsection{Success and Cost Across Planning Models}
\label{sec:model-cost}
\begin{table}[!htbp]
\centering
\caption{\textbf{RoboDojo success and cost across planners.}
}
\label{tab:llm-direct-manipisa}
\begingroup
\footnotesize
\setlength{\tabcolsep}{3pt}
\renewcommand{\arraystretch}{1.12}
\begin{tabular}{@{}lrrrr@{}}
\toprule
& \multicolumn{2}{c}{SR (\%)} & \multicolumn{2}{c}{CPS (\$)} \\
\cmidrule(lr){2-3}\cmidrule(l){4-5}
LLM & Direct & ManipISA & Direct & ManipISA \\
\midrule
DeepSeek Flash~\cite{zhang2026astrarobodojo} & 1.92 & \textbf{32.65} & -- & 0.4592 \\
Qwen3.8-Flash-Next~\cite{yuan2026unirobotagent} & 0.83 & 24.60 & -- & 0.6509 \\
GPT-6 Astra~\cite{galbot2026embodied} & 26.00$^{\dagger}$ & \textbf{57.14} & 110.8271$^{\dagger}$ & \textbf{17.8981} \\
Claude Fable 5.2 & 53.33 & \textbf{54.76} & 5.0978 & 11.0996 \\
\bottomrule
\end{tabular}
\endgroup
\par\vspace{2pt}
\begin{minipage}{\columnwidth}
\scriptsize
The Qwen3.8-Flash-Next Direct success rate is the RoboProbe reference reported in~\cite{yuan2026unirobotagent}, as listed in Table~\ref{tab:robodojo-model-harness}.
$^{\dagger}$ The Astra Direct results refer to GAP Direct on a ten-task RoboDojo subset~\cite{galbot2026embodied}; CPS is estimated from token usage.
\end{minipage}
\end{table}

With Qwen3.8-Flash-Next, ManipISA achieves a success rate of 24.60\%, a Score of 29.80, and a CPS of \$0.6509.
The published uni-robot-agent configuration with Qwen3.8-Flash-Next achieves 25.00\% success at an estimated CPS of \$4.74~\cite{yuan2026unirobotagent}.
ManipISA achieves a similar success rate at approximately one-seventh the CPS.

\paragraph{The instruction interface also supports frontier planners.}
With Astra, ManipISA reaches 57.14\% success and a Score of 61.31, while Fable reaches 54.76\% success.
For Astra, success reaches 62.50\% on both Long-Horizon and Open tasks, demonstrating that the interface supports sustained multi-step execution and instruction following.
The Astra configuration has a CPS of \$17.8981, compared with \$110.8271 for the published GAP Direct reference~\cite{su2026astra}.
Table~\ref{tab:llm-direct-manipisa} demonstrates the applicability of the instruction interface across model families and cost levels.

\paragraph{Planner choice shapes task performance and cost efficiency.}
Across all scored episodes, Fable Direct high achieves a success rate of 53.33\%; with ManipISA, the success rate is 54.76\%.
The corresponding CPS values are \$5.0978 and \$11.0996.

ManipISA is designed to compensate for a planner's deficiencies in geometric motion computation and execution verification through a structured runtime. Stronger models such as Fable may have fewer deficiencies in these aspects, leaving less room for performance gains to offset the additional interaction cost. This may explain the small difference in reported success rates and the higher CPS.

Alongside the DeepSeek results, this identifies a practical system-design choice: pairing reliable execution with affordable planning is central to translating task capability into cost efficiency.

\subsection{Cost Efficiency Across Benchmarks}
\label{sec:cross-benchmark}
\begin{table}[!htbp]
\centering
\caption{\textbf{DeepSeek across three benchmarks.}}
\label{tab:deepseek-direct-three-benchmarks}
\begingroup
\footnotesize
\setlength{\tabcolsep}{5pt}
\renewcommand{\arraystretch}{1.12}
\begin{tabular}{@{}lrrrr@{}}
\toprule
& \multicolumn{2}{c}{SR (\%)} & \multicolumn{2}{c}{CPS (\$)} \\
\cmidrule(lr){2-3}\cmidrule(l){4-5}
Benchmark & Direct & ManipISA & Direct & ManipISA \\
\midrule
RoboDojo & 1.92 & \textbf{32.65} & -- & 0.4592 \\
RoboTwin 2.0 & 4.00 & \textbf{50.00} & -- & 0.3431 \\
RoboCasa365 & 0.00 & \textbf{9.68} & -- & 0.6042 \\
\bottomrule
\end{tabular}
\endgroup
\par\vspace{2pt}
\begin{minipage}{\columnwidth}
\scriptsize

\end{minipage}
\end{table}

\paragraph{Cost efficiency across diverse manipulation environments.}
We extend our evaluation to bimanual and household manipulation using the same DeepSeek planner, examining ManipISA across a broader range of task environments (Table~\ref{tab:deepseek-direct-three-benchmarks}).
ManipISA achieves success rates of 50.00\% on RoboTwin Clean and 9.68\% on the RoboCasa365 , with corresponding CPS values of \$0.3431 and \$0.6042.
For reference, the published native-tool baselines report success rates of 4.00\% and 0.00\% on these two benchmarks, respectively~\cite{huang2026arena}.
Together with the RoboDojo results, these findings demonstrate low-cost manipulation across different task environments, with CPS below \$0.67 on all three evaluated benchmarks.
\section{Ablation Studies}
\label{sec:ablation}

We examine how perception support, execution control, and visual feedback contribute to task success and inference cost.
We fix DeepSeek Flash/high and compare the full runtime and four variants.

\begin{table}[!htbp]
\centering
\caption{\textbf{Runtime ablations on RoboDojo.}}
\label{tab:runtime-ablation}
\begingroup
\footnotesize
\setlength{\tabcolsep}{2.5pt}
\renewcommand{\arraystretch}{1.15}
\begin{tabular}{@{}llrrr@{}}
\toprule
 & Configuration & SR (\%) & Score & CPS (\$) \\
\midrule
A & Full ManipISA & \textbf{32.65} & \textbf{39.18} & \textbf{0.4592} \\
B & w/o SAM & 22.22 & 26.59 & 1.1877 \\
C & w/o tracking stops + settling & 26.98 & 32.27 & 0.8205 \\
D & On-demand images & 18.25 & 22.95 & 1.0549 \\
E & w/o tracking stops & 28.57 & 33.57 & 0.7352 \\
\bottomrule
\end{tabular}
\endgroup
\par\vspace{2pt}
\begin{minipage}{\columnwidth}
\scriptsize
The Full ManipISA results are taken from the main evaluation with 10 random seeds, whereas the ablated variants use 3 random seeds.

\end{minipage}
\end{table}

\paragraph{Reliability mechanisms improve cost efficiency.}
The full runtime achieves 32.65\% success, a Score of 39.18, and \$0.4592 CPS, while all four ablations reduce success and increase CPS.
Removing any of the evaluated components raises the cost per success to $1.60$--$2.59\times$ that of the full configuration.

\paragraph{Perception makes explicit action semantics usable.}
Removing SAM lowers success from 32.65\% to 22.22\% and Score from 39.18 to 26.59, while increasing CPS by a factor of $2.59$.
The drop highlights the role of perception in the ISA separation: the planner must first ground an instruction in a usable spatial target before the runtime can solve and verify the motion.
Perception support and structured execution therefore complement each other in turning an action instruction into a successful physical interaction.

\paragraph{Active execution control complements endpoint feedback.}
Both variants C and E retain measured-pose errors and arrival status.
Removing tracking stops alone while retaining endpoint settling (E) yields 28.57\% success and \$0.7352 CPS, compared with 32.65\% and \$0.4592 for Full.
With tracking stops disabled, retaining settling (E versus C) increases success from 26.98\% to 28.57\% and lowers CPS from \$0.8205 to \$0.7352.
These results support tracking-based intervention during motion and show an additional benefit from endpoint settling when tracking stops are disabled.

\paragraph{Fresh observations improve decisions and cost efficiency.}
Replacing automatic post-action images with on-demand images lowers success to 18.25\% and raises CPS to \$1.0549, $2.30\times$ the full configuration.
On-demand observation adds a decision about when to request an image, while automatic feedback supplies the current scene after each action.
For ManipISA's one-action-per-cell loop, this result favors synchronizing observation with execution so that the next target can be chosen from the outcome of the preceding action.

In every comparison, the full runtime maintains higher success and lower CPS, reinforcing the contribution of these components to both manipulation performance and cost efficiency.

\section{Limitations and Future Work}
\label{sec:limitations}
Although ManipISA achieves competitive task performance and low CPS on the evaluated simulation benchmarks, several limitations remain.
ManipISA verifies commanded motion, but geometric arrival does not certify a stable grasp or successful task completion.
Performance still depends on visual grounding and the planner's target selection, while precise, contact-rich manipulation remains challenging.
Our evaluation is limited to simulation; robustness to calibration error, sensing noise, and unmodeled contact dynamics on physical robots remains to be established.
Future work will combine the instruction interface with force or tactile feedback and adaptive low-level control, and evaluate transfer across robot embodiments.

The current evaluation also has limits in coverage and comparability.
Future work will expand matched evaluations with a frozen runtime, assess end-to-end deployment costs, and investigate whether interaction traces can train open-weight planners to use the instruction interface more effectively.

\section{Conclusion}
\label{sec:conclusion}

We presented ManipISA, a robot instruction execution framework that applies the layered abstraction of computer ISAs to separate LLM planning from motion execution and verification.
Explicit action semantics connect the planner to a runtime that solves motions, monitors execution, and verifies measured arrival, while visual and state feedback closes the replanning loop.
On the evaluated simulation tasks and model configurations, ManipISA achieves competitive manipulation performance with a low-cost DeepSeek planner.
The ablation results provide preliminary evidence for the potential benefits of perception support, execution monitoring, and fresh post-action feedback.
These findings motivate further investigation of structured instruction execution for balancing task success and CPS.

\section*{LLM Usage Statement}
We used OpenAI Codex to assist with drafting, translating, and revising.
Its assistance included suggesting wording, organizing paragraphs, and preparing preliminary text for author revision. The authors reviewed and verified the resulting content and take full responsibility for the final manuscript.

{
    \small
    \bibliographystyle{ieeenat_fullname}
    \bibliography{main,related_work,experiments}

\begin{thebibliography}{30}
\providecommand{\natexlab}[1]{#1}
\providecommand{\url}[1]{\texttt{#1}}
\expandafter\ifx\csname urlstyle\endcsname\relax
  \providecommand{\doi}[1]{doi: #1}\else
  \providecommand{\doi}{doi: \begingroup \urlstyle{rm}\Url}\fi

\bibitem[{Anthropic}(2025)]{Anthropic_CodeExecutionMCP}
{Anthropic}.
\newblock {Code Execution with MCP: Building More Efficient Agents}.
\newblock \url{https://www.anthropic.com/engineering/code-execution-with-mcp},
  2025.
\newblock Accessed November 16, 2026.

\bibitem[{Anthropic}(2026)]{Anthropic_Fable52}
{Anthropic}.
\newblock {Introducing Claude Fable 5.2 and Claude Mythos 5.2}.
\newblock \url{https://www.anthropic.com/claude-fable-and-mythos-5-2}, 2026.
\newblock Accessed November 16, 2026.

\bibitem[Carion et~al.(2025)Carion, Gustafson, Hu, Debnath, Hu, Suris, Ryali,
  Alwala, Khedr, Huang, Lei, Ma, Guo, Kalla, Marks, Greer, Wang, Sun,
  R{\"a}dle, Afouras, Mavroudi, Xu, Wu, Zhou, Momeni, Hazra, Ding, Vaze,
  Porcher, Li, Li, Kamath, Cheng, Doll{\'a}r, Ravi, Saenko, Zhang, and
  Feichtenhofer]{carion2025sam3}
Nicolas Carion, Laura Gustafson, Yuan-Ting Hu, Shoubhik Debnath, Ronghang Hu,
  Didac Suris, Chaitanya Ryali, Kalyan~Vasudev Alwala, Haitham Khedr, Andrew
  Huang, Jie Lei, Tengyu Ma, Baishan Guo, Arpit Kalla, Markus Marks, Joseph
  Greer, Meng Wang, Peize Sun, Roman R{\"a}dle, Triantafyllos Afouras,
  Effrosyni Mavroudi, Katherine Xu, Tsung-Han Wu, Yu Zhou, Liliane Momeni,
  Rishi Hazra, Shuangrui Ding, Sagar Vaze, Francois Porcher, Feng Li, Siyuan
  Li, Aishwarya Kamath, Ho~Kei Cheng, Piotr Doll{\'a}r, Nikhila Ravi, Kate
  Saenko, Pengchuan Zhang, and Christoph Feichtenhofer.
\newblock {SAM 3: Segment Anything with Concepts}.
\newblock \emph{arXiv preprint arXiv:2511.16719}, 2025.

\bibitem[Chen et~al.(2025)Chen, Chen, Chen, Cai, Liu, Li, Liang, Lin, Ge, Gu,
  Deng, Guo, Nian, Xie, Chen, Su, Xu, Liu, Hu, ang Gao, Wang, Liang, Qin, Yang,
  Luo, and Mu]{chen2025robotwin2}
Tianxing Chen, Zanxin Chen, Baijun Chen, Zijian Cai, Yibin Liu, Zixuan Li,
  Qiwei Liang, Xianliang Lin, Yiheng Ge, Zhenyu Gu, Weiliang Deng, Yubin Guo,
  Tian Nian, Xuanbing Xie, Qiangyu Chen, Kailun Su, Tianling Xu, Guodong Liu,
  Mengkang Hu, Huan ang Gao, Kaixuan Wang, Zhixuan Liang, Yusen Qin, Xiaokang
  Yang, Ping Luo, and Yao Mu.
\newblock {RoboTwin 2.0: A Scalable Data Generator and Benchmark with Strong
  Domain Randomization for Robust Bimanual Robotic Manipulation}.
\newblock \emph{arXiv preprint arXiv:2506.18088}, 2025.

\bibitem[Chen et~al.(2026)Chen, Chen, Li, Tang, Su, Lu, Wan, Chen, Liu, Yan,
  Su, Dou, Wang, Zhang, Liu, Qin, Liang, Wu, Lin, Lin, Wang, He, Wu, Wu, Zhou,
  Lei, Yu, Ji, Jin, Lin, Li, Xiong, Xu, Li, Chai, Xie, Wang, Mu, Dong, Matusik,
  Ding, Ding, Luo, and Tomizuka]{chen2026robodojo}
Tianxing Chen, Yue Chen, Zixuan Li, Junyuan Tang, Kailun Su, Haoran Lu, Weijie
  Wan, Baijun Chen, Songling Liu, Haowen Yan, Honghao Su, Zhiyang Dou, Kaixuan
  Wang, Dandan Zhang, Yunze Liu, Yan Qin, Qiwei Liang, Qiwei Wu, Zijian Lin,
  Wenwei Lin, Yuran Wang, Minghua He, Tianshu Wu, Ruihai Wu, Jingquan Zhou,
  Kai-Chong Lei, Haibao Yu, Yuanfeng Ji, Weiyang Jin, Guanyu Lin, Xiaofan Li,
  Qi Xiong, Renjing Xu, Zhongyu Li, Wenhao Chai, Enze Xie, Ziwei Wang, Yao Mu,
  Hao Dong, Wojciech Matusik, Mingyu Ding, Wenbo Ding, Ping Luo, and Masayoshi
  Tomizuka.
\newblock {RoboDojo: A Unified Sim-and-Real Benchmark for Comprehensive
  Evaluation of Generalist Robot Manipulation Policies}.
\newblock \emph{arXiv preprint arXiv:2607.04434}, 2026.

\bibitem[Fu et~al.(2026)Fu, Yu, El-Refai, Kou, Xue, Huang, Xiao, Wang, Niu, Li,
  Shi, Wu, Sastry, Zhu, Goldberg, and Fan]{fu2026capx}
Letian Fu, Justin Yu, Karim El-Refai, Ethan Kou, Haoru Xue, Huang Huang, Wenli
  Xiao, Guanzhi Wang, Dantong Niu, Fei-Fei Li, Guanya Shi, Jiajun Wu, Shankar
  Sastry, Yuke Zhu, Ken Goldberg, and Linxi~"Jim" Fan.
\newblock {CaP-X: A Framework for Benchmarking and Improving Coding Agents for
  Robot Manipulation}.
\newblock \emph{arXiv preprint arXiv:2603.22435}, 2026.

\bibitem[{Galbot Team} et~al.(2026){Galbot Team}, Chen, Cheng, Deng, Ding,
  Dong, Gao, Jia, Li, Li, Lian, Liang, Lin, Liu, Liu, Liu, Ma, Qi, Su, Wang,
  Xu, Xu, Xu, Xu, Yan, Yan, Yi, Yu, Zhang, Zhang, Zhang, Zhang, Zheng, and
  Zhu]{galbot2026embodied}
{Galbot Team}, Xuchuan Chen, Xiaoqian Cheng, Yu Deng, Lihe Ding, Shaocong Dong,
  Xiangjun Gao, Haozhe Jia, Zekai Li, Zhoujian Li, Yunrui Lian, Sikai Liang,
  Chenghuai Lin, Dairu Liu, Jiahang Liu, Qingtao Liu, Yuxuan Ma, Zekun Qi,
  Jiayi Su, He Wang, Ruochen Xu, Tianyu Xu, Xudong Xu, Zhe Xu, Mi Yan, Siming
  Yan, Li Yi, Ruixi Yu, Jinlu Zhang, Yintianrun Zhang, Zhikai Zhang, Zhizheng
  Zhang, Yixin Zheng, and Weiyi Zhu.
\newblock {Systematically Exploring the Capabilities of GPT-6 Astra as Embodied
  Policies}.
\newblock \emph{arXiv preprint arXiv:2609.38537}, 2026.

\bibitem[Gao et~al.(2026)Gao, Zeng, Zhou, Ge, Shangguan, Wang, Wan, Zheng, Zhu,
  Li, Wu, Wang, He, Jia, Wu, and He]{gao2026hexashell}
Hongcheng Gao, Jianshu Zeng, Alex Zhou, Shijia Ge, Xuan Shangguan, Yazhe Wang,
  Yexing Wan, Zelin Zheng, Jay Zhu, Xiping Li, Di Wu, Yongli Wang, Lingyu He,
  Zhiqi Jia, Sihang Wu, and Xiao He.
\newblock {HexaShell: A Universal Harness for Robot Coding Agents in Simulation
  and the Real World}.
\newblock \emph{arXiv preprint arXiv:2610.23479}, 2026.

\bibitem[Guo et~al.(2026{\natexlab{a}})Guo, Li, Li, Chen, Sun, Su, Wang, Zhang,
  Li, and Liu]{guo2026xwam}
Jun Guo, Qiwei Li, Peiyan Li, Zilong Chen, Nan Sun, Yifei Su, Heyun Wang, Yuan
  Zhang, Xinghang Li, and Huaping Liu.
\newblock {Unified 4D World Action Modeling from Video Priors with Asynchronous
  Denoising}.
\newblock \emph{arXiv preprint arXiv:2604.26694}, 2026{\natexlab{a}}.

\bibitem[Guo et~al.(2026{\natexlab{b}})Guo, Mo, Wang, Zhang, Wang, Deng, Zhang,
  Rao, and Hu]{guo2026robodawn}
Meng-Hao Guo, Zhe-Han Mo, Jia-Jun Wang, Yi Zhang, Kejin Wang, Yi-Xuan Deng,
  Jia-Peng Zhang, Yongming Rao, and Shi-Min Hu.
\newblock {Transferring the Intelligence of VLMs to Robotic Control}.
\newblock \emph{arXiv preprint arXiv:2609.22966}, 2026{\natexlab{b}}.

\bibitem[Huang et~al.(2026)Huang, Zhao, Li, Zhang, Wei, Li, Yang, Zhou, Chen,
  and Li]{huang2026arena}
Haojian Huang, Pukun Zhao, Zexi Li, Yehang Zhang, Yangkai Wei, Wenqian Li, Han
  Yang, Kaiwen Zhou, Ying-Cong Chen, and Yinchuan Li.
\newblock {Are Frontier VLM Agents Ready to Be Robot Generalists? An Empirical
  Study with the Embodied Agent Arena}.
\newblock \emph{arXiv preprint arXiv:2610.00854}, 2026.

\bibitem[Huang et~al.(2022)Huang, Xia, Xiao, Chan, Liang, Florence, Zeng,
  Tompson, Mordatch, Chebotar, Sermanet, Brown, Jackson, Luu, Levine, Hausman,
  and Ichter]{huang2022innermonologue}
Wenlong Huang, Fei Xia, Ted Xiao, Harris Chan, Jacky Liang, Pete Florence, Andy
  Zeng, Jonathan Tompson, Igor Mordatch, Yevgen Chebotar, Pierre Sermanet, Noah
  Brown, Tomas Jackson, Linda Luu, Sergey Levine, Karol Hausman, and Brian
  Ichter.
\newblock {Inner Monologue: Embodied Reasoning through Planning with Language
  Models}.
\newblock \emph{arXiv preprint arXiv:2207.05608}, 2022.

\bibitem[Liang et~al.(2022)Liang, Huang, Xia, Xu, Hausman, Ichter, Florence,
  and Zeng]{liang2022codeaspolicies}
Jacky Liang, Wenlong Huang, Fei Xia, Peng Xu, Karol Hausman, Brian Ichter, Pete
  Florence, and Andy Zeng.
\newblock {Code as Policies: Language Model Programs for Embodied Control}.
\newblock \emph{arXiv preprint arXiv:2209.07753}, 2022.

\bibitem[Liu et~al.(2026)Liu, Dong, Ye, Yuan, Jiang, Yang, Cao, Liu, Sun, Guo,
  Liu, Ke, Pan, Wu, Cheng, Ren, Zhang, Cui, Zhao, Zhang, Xu, Yang, Zhang, Niu,
  Zhu, Zhang, and Zhao]{liu2026g05}
Yicheng Liu, Zibin Dong, Baijun Ye, Tianyuan Yuan, Tao Jiang, Anqi Yang,
  Shicheng Cao, Haonan Liu, Yue Sun, Zihan Guo, Xiao Liu, Dong Ke, Changxun
  Pan, Chenru Wu, Tailai Cheng, Xiaoshu Ren, Xinlei Zhang, Jianning Cui, Zijie
  Zhao, Haoyu Zhang, Kaiming Xu, Haodong Yang, Bowen Zhang, Jiahui Niu,
  Shaoting Zhu, Shiduo Zhang, and Hang Zhao.
\newblock {G0.5: One Autoregressive Stream for Robot Reasoning and Action}.
\newblock \emph{arXiv preprint arXiv:2608.11739}, 2026.

\bibitem[Lu et~al.(2026)Lu, Wu, Kou, Lin, Fu, Xiao, Mandlekar, Xu, Shi,
  Goldberg, Chen, Chowdhury, Kautz, Zhu, Fan, and Wang]{lu2026aspire}
Runyu Lu, Yubo Wu, Ethan Kou, Haotian Lin, Letian Fu, Wenli Xiao, Ajay
  Mandlekar, Yinzhen Xu, Guanya Shi, Ken Goldberg, Ang Chen, Mosharaf
  Chowdhury, Jan Kautz, Yuke Zhu, Linxi~"Jim" Fan, and Guanzhi Wang.
\newblock {ASPIRE: Agentic /Skills Discovery for Robotics}.
\newblock \emph{arXiv preprint arXiv:2607.00272}, 2026.

\bibitem[Nasiriany et~al.(2026)Nasiriany, Nasiriany, Maddukuri, and
  Zhu]{nasiriany2026robocasa365}
Soroush Nasiriany, Sepehr Nasiriany, Abhiram Maddukuri, and Yuke Zhu.
\newblock {RoboCasa365: A Large-Scale Simulation Framework for Training and
  Benchmarking Generalist Robots}.
\newblock In \emph{International Conference on Learning Representations
  (ICLR)}, 2026.

\bibitem[{OpenAI}(2026)]{OpenAI_GPT6Astra}
{OpenAI}.
\newblock {GPT-6 Astra: A New Generation of Intelligence}.
\newblock \url{https://openai.com/index/gpt-6-astra/}, 2026.
\newblock Accessed November 16, 2026.

\bibitem[{Physical Intelligence} et~al.(2025){Physical Intelligence}, Black,
  Brown, Darpinian, Dhabalia, Driess, Esmail, Equi, Finn, Fusai, Galliker,
  Ghosh, Groom, Hausman, Ichter, Jakubczak, Jones, Ke, LeBlanc, Levine,
  Li-Bell, Mothukuri, Nair, Pertsch, Ren, Shi, Smith, Springenberg, Stachowicz,
  Tanner, Vuong, Walke, Walling, Wang, Yu, and
  Zhilinsky]{physicalintelligence2025pi05}
{Physical Intelligence}, Kevin Black, Noah Brown, James Darpinian, Karan
  Dhabalia, Danny Driess, Adnan Esmail, Michael Equi, Chelsea Finn, Niccolo
  Fusai, Manuel~Y. Galliker, Dibya Ghosh, Lachy Groom, Karol Hausman, Brian
  Ichter, Szymon Jakubczak, Tim Jones, Liyiming Ke, Devin LeBlanc, Sergey
  Levine, Adrian Li-Bell, Mohith Mothukuri, Suraj Nair, Karl Pertsch, Allen~Z.
  Ren, Lucy~Xiaoyang Shi, Laura Smith, Jost~Tobias Springenberg, Kyle
  Stachowicz, James Tanner, Quan Vuong, Homer Walke, Anna Walling, Haohuan
  Wang, Lili Yu, and Ury Zhilinsky.
\newblock {$\pi_{0.5}$: a Vision-Language-Action Model with Open-World
  Generalization}.
\newblock \emph{arXiv preprint arXiv:2504.16054}, 2025.

\bibitem[{Qoo Tech}()]{QooTech_Q0Preview}
{Qoo Tech}.
\newblock {Q0-Preview}.
\newblock \url{https://github.com/XPolicyLab/XPolicyLab}.
\newblock Source: \texttt{policy/Q0\_Preview}, revision \texttt{6baccd5}.
  Accessed November 12, 2026.

\bibitem[{RoboDojo Team}()]{robodojoLeaderboard}
{RoboDojo Team}.
\newblock {RoboDojo Sim Leaderboard}.
\newblock \url{https://robodojo-benchmark.com/leaderboard?bench=sim}.
\newblock Archived leaderboard snapshot supplied for this comparison. Accessed
  November 16, 2026.

\bibitem[Si et~al.(2026)Si, Bi, Yang, Ni, Huang, Wang, Jiang, Zhang, Ruan,
  Zhang, Wang, Li, Feng, Dong, and Zhou]{si2026pyrua}
Ruiyang Si, Jianxin Bi, Shunyu Yang, Rui Ni, Wenbo Huang, Qiang Wang, Shulong
  Jiang, Yintianrun Zhang, Feixiang Ruan, Kewei Zhang, Duomin Wang, Xiuyu Li,
  Haiwen Feng, Zhen Dong, and Daquan Zhou.
\newblock {Fewer Tokens, Better Action: GPT-6 Astra Robot Agents with 14\%
  Higher Success Rate but 65\% Fewer Tokens}.
\newblock \emph{arXiv preprint arXiv:2610.01939}, 2026.

\bibitem[Singh et~al.(2023)Singh, Blukis, Mousavian, Goyal, Xu, Tremblay, Fox,
  Thomason, and Garg]{singh2023progprompt}
Ishika Singh, Valts Blukis, Arsalan Mousavian, Ankit Goyal, Danfei Xu, Jonathan
  Tremblay, Dieter Fox, Jesse Thomason, and Animesh Garg.
\newblock {ProgPrompt: Generating Situated Robot Task Plans using Large
  Language Models}.
\newblock In \emph{IEEE International Conference on Robotics and Automation
  (ICRA)}, 2023.

\bibitem[Su et~al.(2026)Su, Zheng, Yan, Yi, Zhang, and Wang]{su2026astra}
Jiayi Su, Yixin Zheng, Mi Yan, Li Yi, Zhizheng Zhang, and He Wang.
\newblock {GPT 6 Astra as an Embodied Policy}.
\newblock \url{https://github.com/anonymous-report-421/GPT-as-Policy}, 2026.
\newblock Technical report and code. Accessed November 16, 2026.

\bibitem[Wang et~al.(2026{\natexlab{a}})Wang, Shi, Xu, Wang, Zhao, Xia, Liao,
  Peng, Bi, Ma, Liu, Wang, Wang, Wu, Dong, Su, Huang, Guo, Du, Wang, and
  Xu]{wang2026auriga}
Chengcheng Wang, Yuheng Shi, Siyu Xu, Yutong Wang, Jinjing Zhao, Chenghao Xia,
  Jinqi Liao, Jiankun Peng, Ligong Bi, Yuechuan Ma, Jiaqi Liu, Wenbo Wang,
  Zijian Wang, Yuemin Wu, Minjing Dong, Xiu Su, Tao Huang, Jianyuan Guo,
  Chengbin Du, Yunke Wang, and Chang Xu.
\newblock {Auriga Technical Report: A Task-Agnostic Agent Harness for Zero-Shot
  Embodied Manipulation}.
\newblock \emph{arXiv preprint arXiv:2611.01112}, 2026{\natexlab{a}}.

\bibitem[Wang et~al.(2026{\natexlab{b}})Wang, Huang, Li, Zhang, Liang, Jin,
  Chen, Chi, Zhou, Yu, Wang, Rui, Yao, Yuan, Shen, Zhu, Zhu, Gao, Chi, He,
  Zhang, Dong, Shao, and Zhao]{wang2026openwam}
Yuran Wang, Siqiao Huang, Mingleyang Li, Chenhao Zhang, Jiaqi Liang, Weiyang
  Jin, Yue Chen, Xuemin Chi, Donghao Zhou, Qize Yu, Yu-Kai Wang, Yuhan Rui,
  Shenzhe Yao, Zhen Yuan, Zhenhao Shen, Kefei Zhu, Zijie Zhu, Ning Gao, Xiaowei
  Chi, Guanqi He, Shanghang Zhang, Hao Dong, Lin Shao, and Hang Zhao.
\newblock {OpenWAM: An Open, Modular Exploration Towards Systematic
  World-Action Model Pretraining}.
\newblock \emph{arXiv preprint arXiv:2609.07398}, 2026{\natexlab{b}}.

\bibitem[Waterman et~al.(2014)Waterman, Lee, Patterson, and
  Asanovi\'{c}]{waterman2014riscv}
Andrew Waterman, Yunsup Lee, David~A. Patterson, and Krste Asanovi\'{c}.
\newblock {The RISC-V Instruction Set Manual, Volume I: User-Level ISA, Version
  2.0}.
\newblock Technical Report UCB/EECS-2014-54, EECS Department, University of
  California, Berkeley, 2014.

\bibitem[{Xiaomi Robotics Team} et~al.(2026){Xiaomi Robotics Team}, Guo, Jin,
  Li, Li, Li, Liu, Peng, Qin, Su, Sun, Sun, Suo, Wang, Wang, Wu, Xia, Zhang,
  Zhao, Chen, Chen, He, Li, Li, Li, Qu, Song, Xiang, Xie, Xu, Ye, Ye, Zhao, and
  Zhou]{xiaomiroboticsteam2026xr1}
{Xiaomi Robotics Team}, Jun Guo, Piaopiao Jin, Jason Li, Peiyan Li, Yingyan Li,
  Futeng Liu, Wanli Peng, Optimus Qin, Yifei Su, Nan Sun, Qiao Sun, Runze Suo,
  Heyun Wang, Yunhong Wang, Rujie Wu, Caoyu Xia, Lina Zhang, Jack Zhao,
  Guoliang Chen, Wenlong Chen, Xinze He, Bin Li, Qing Li, Zhuorong Li, Heng Qu,
  Wenxuan Song, Diyun Xiang, Yifan Xie, Peiran Xu, Hangjun Ye, Wen Ye, Han
  Zhao, and Quanyun Zhou.
\newblock {Xiaomi-Robotics-1: Scaling Vision-Language-Action Models with over
  100K Hours of Real-World Trajectories}.
\newblock \emph{arXiv preprint arXiv:2607.15330}, 2026.

\bibitem[Yuan et~al.(2026{\natexlab{a}})Yuan, Zuo, Huang, Zhang, Park, Yang,
  Zhang, Chen, Ouyang, He, Lv, Wu, Liu, Zhao, Luo, Li, Qian, Ge, ang Gao, Yang,
  Deng, Xu, Huang, Zhou, Xu, Liu, Abbeel, and Ding]{yuan2026unirobotagent}
Jiarui Yuan, Yuxin Zuo, Xiaoyu Huang, Wenbo Zhang, Kwanyoung Park, Junlin Yang,
  Tianxiang Zhang, Ruoqu Chen, Yutao Ouyang, Bingxiang He, Xingtai Lv, Hongjin
  Wu, Jiajun Liu, Jiahao Zhao, Tianwei Luo, Haozhan Li, Cheng Qian, Jiaxin Ge,
  Huan ang Gao, Kaisen Yang, Jiaqi Deng, Qixin Xu, Siqiao Huang, Bowen Zhou,
  Mengdi Xu, Zhiyuan Liu, Pieter Abbeel, and Ning Ding.
\newblock {Democratizing Robot-Use Agents: A Unified Harness with Open Models}.
\newblock \emph{arXiv preprint arXiv:2611.01560}, 2026{\natexlab{a}}.

\bibitem[Yuan et~al.(2026{\natexlab{b}})Yuan, Dong, Liu, and
  Zhao]{yuan2026fastwam}
Tianyuan Yuan, Zibin Dong, Yicheng Liu, and Hang Zhao.
\newblock {Fast-WAM: Do World Action Models Need Test-time Future Imagination?}
\newblock \emph{arXiv preprint arXiv:2603.16666}, 2026{\natexlab{b}}.

\bibitem[Zhang et~al.(2026)Zhang, Wang, Ouyang, Huang, Li, Su, Jin, Chai,
  Liang, Dou, Chen, and Chen]{zhang2026astrarobodojo}
Wenbo Zhang, Kaixuan Wang, Yutao Ouyang, Xiaoyu Huang, Liyang Li, Kailun Su,
  Weiyang Jin, Wenhao Chai, Haotian Liang, Zhiyang Dou, Yue Chen, and Tianxing
  Chen.
\newblock {An Unexpected Robot Policy: Early Evaluations of GPT-6 Astra on
  RoboDojo and Beyond}.
\newblock \emph{arXiv preprint arXiv:2609.24170}, 2026.

\end{thebibliography}
}

\end{document}